\documentclass[letterpaper]{article} 
\usepackage{aaai2027}  
\usepackage[hyphens]{url}  
\usepackage{graphicx} 
\usepackage{natbib}  
\usepackage{caption} 
\usepackage{algorithm}
\usepackage{algorithmic}

\usepackage{newfloat}
\usepackage{listings}
\DeclareCaptionStyle{ruled}{labelfont=normalfont,labelsep=colon,strut=off} 
\floatstyle{ruled}
\newfloat{listing}{tb}{lst}{}
\floatname{listing}{Listing}

\usepackage{booktabs}

\usepackage{amsmath}
\usepackage{array}
\usepackage{xcolor}
\usepackage{colortbl}
\usepackage{multirow}
\usepackage{makecell}

\definecolor{best_blue}{HTML}{0000FF}
\definecolor{worst_red}{HTML}{FF6666}

\definecolor{blue_1}{RGB}{240,245,254}
\definecolor{gary_1}{RGB}{239,239,239}
\definecolor{pink_1}{RGB}{250,239,239}

\definecolor{ours_bg}{HTML}{F5FAFE}
\definecolor{sec_color}{HTML}{EEEEEE}

\usepackage[most]{tcolorbox}
\newcommand{\dmos}[2]{#1\,\textcolor{gray!85}{\raisebox{0.08ex}{\fontsize{8.5pt}{8pt}\selectfont{$\pm$#2}}}}

\newcommand{\bdmos}[2]{\textbf{#1}\,\textcolor{gray!85}{\raisebox{0.08ex}{\fontsize{8.5pt}{8pt}\selectfont{\boldmath$\pm$#2}}}}

\title{Janus-Talker: Dual-Route Affective-Cognitive Empathy Understanding \\ for Conversational Speech Synthesis}

\author{
    Zhenqi Jia\textsuperscript{\rm 1,\rm 2,\rm 3},
    Yuan Zhao\textsuperscript{\rm 1,\rm 2},
    Yifan Hu\textsuperscript{\rm 1,\rm 3},
    Shuwei He\textsuperscript{\rm 4},
    Rui Liu\textsuperscript{\rm 1,\rm 2,\rm 3}\corresponding,
    Haizhou Li\textsuperscript{\rm 5}
}

\affiliations{
    \textsuperscript{\rm 1}Inner Mongolia University, Hohhot, China\\
    \textsuperscript{\rm 2}Inner Mongolia Institute of Artificial Intelligence, Hohhot, China\\
    \textsuperscript{\rm 3}Inner Mongolia Key Laboratory of Multilingual Artificial Intelligence Technology, Hohhot, China\\
    \textsuperscript{\rm 4}Baidu Inc., Shenzhen, China\\
    \textsuperscript{\rm 5}The Chinese University of Hong Kong, Shenzhen, China
}

\begin{document}

\maketitle

\begin{abstract}
Conversational Speech Synthesis (CSS) aims to generate natural and empathic speech in user-agent interactions. Existing empathic CSS methods usually directly predict the target emotion from dialogue context or further introduce explainable contextual reasoning, such as chain-of-thought and theory-of-mind, to improve empathic understanding. However, the neurobiological dual-route theory of empathy suggests that empathy involves complementary coordination between rapid affective empathy and deliberative cognitive empathy, rather than a single empathic judgment. Without such coordination, models struggle to reconcile surface affective cues with deeper psychological needs, leading to a mismatch between the empathy conveyed by the generated speech and the user's actual needs. To address these issues, we propose \textbf{Janus-Talker}, an empathic CSS framework with affective-cognitive empathy coordination. Specifically, \textit{Rapid Affective Empathy Perception} understands affective change in the context to infer the immediate affective response required by the target utterance. \textit{Deliberative Cognitive Empathy Reasoning} reasons step by step about the causes of the user's affective change and the underlying psychological needs, thereby determining the empathic response stance that the agent should take. \textit{Affective-Cognitive Empathy Coordination} assesses the consistency between affective empathy and cognitive empathy, performs complementary discussion or conflict debate, and generates a reconciled empathic expression description. Finally, \textit{EmoGRPO-based Speech Generation} optimizes candidate speech generation with speech-quality and affective rewards, improving emotional expression while ensuring speech quality. Extensive experiments demonstrate that Janus-Talker achieves strong performance in both speech quality and emotional expression compared with advanced baselines.
\end{abstract}


\section{Introduction}
Conversational Speech Synthesis (CSS) aims to synthesize target speech with appropriate affective prosody in user-agent interactions (UAI) \cite{hu-etal-2025-chain}. In UAI systems, the agent's ability to convey appropriate empathic expression is crucial for improving the user experience \cite{WOS:001539022300007}. As UAI systems are increasingly deployed in embodied intelligence scenarios, such as virtual assistants, voice agents, intelligent robots, smart home devices, and in-vehicle infotainment systems, CSS has become an important component of intelligent interactive systems \cite{zhou2020design, seaborn2021voice}.

\begin{figure}
    \centering
    \includegraphics[width=1\linewidth]{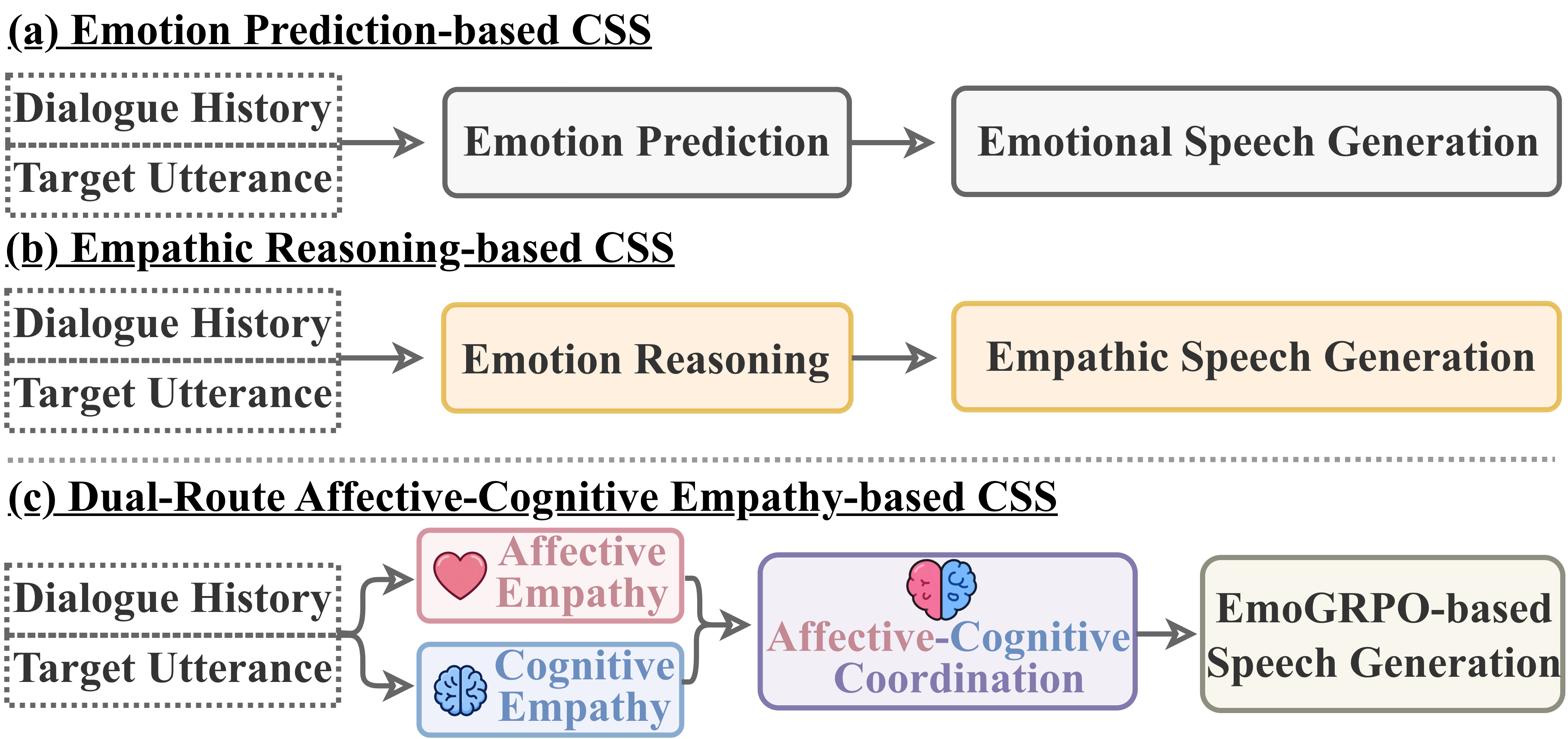}
    \caption{Illustration of emotion prediction-based CSS, empathic reasoning-based CSS, and the proposed dual-route affective-cognitive empathy-based CSS.}
    \label{fig:idea}
\end{figure}

As shown in Fig.~\ref{fig:idea}, existing empathic CSS methods usually infer the target emotion from dialogue context. For example, ECSS \cite{liu2024emotion} represents multimodal dialogue context with a heterogeneous graph to predict the target emotion and intensity. JELLY \cite{cha2025jelly} aligns speech emotion representations with the large language model (LLM) space through an emotion-aware Q-former to infer target emotional expression. AuEmoChat \cite{jia2026auemochat} further learns authentic emotion representations with AuEmoCodec to enhance fine-grained emotional expression. Recent methods further introduce explainable contextual reasoning, such as chain-of-thought and theory-of-mind, to improve the agent's empathic understanding. For example, Chain-Talker \cite{hu-etal-2025-chain} guides speech generation through a chained process consisting of emotion understanding, semantic understanding, and empathic rendering.

Although recent empathic CSS methods improve emotional expressiveness by introducing explainable empathic reasoning, they rarely explicitly model empathy as two complementary routes: \textit{affective empathy}, which rapidly perceives others' affective states, and \textit{cognitive empathy}, which infers others' mental states and psychological needs \cite{hoffman1984interaction, singer2006neuronal}. Moreover, these two routes can modulate each other and jointly influence empathic understanding \cite{meyer2013empathy, fishman2014atypical}. Without such coordination, CSS models struggle to reconcile surface affective cues with deeper psychological needs, leading to a mismatch between the empathic stance conveyed by the generated speech and the user's actual needs. Therefore, a more reasonable empathic CSS framework should model affective empathy, cognitive empathy, and their coordination for empathic speech generation.

To address the above issues, we propose \textbf{Janus-Talker}, an empathic CSS framework inspired by the neurobiological dual-route theory of empathy. Specifically, \textit{Rapid Affective Empathy Perception} captures affective change in the context through one-step rapid perception, forming an affective empathy description of the user’s affective change and the immediate affective response required by the target utterance. \textit{Deliberative Cognitive Empathy Reasoning} focuses on deeper mental-state understanding and progressively reasons about the possible causes of the user’s affective change, the underlying psychological needs, and the empathic response stance that the agent should adopt. To form a unified and reliable basis for expression from the two types of empathic information, \textit{Affective–Cognitive Empathy Coordination} further determines whether affective perception and cognitive reasoning are consistent: when they provide consistent or complementary evidence, the module integrates them through discussion to form a more complete empathic judgment; when they are inconsistent, it performs conflict debate to re-examine surface affective cues and deeper cognitive interpretations, ultimately producing a unified \textit{Reconciled Empathic Expression} as the empathic condition for subsequent speech generation. Finally, we design \textit{EmoGRPO-based Speech Generation}, which learns generation preferences among multiple candidate speech outputs through group relative policy optimization and combines speech quality rewards with affective rewards, enabling the model to generate more emotionally expressive speech while maintaining speech quality. Extensive experiments demonstrate that affective perception, cognitive reasoning, affective-cognitive coordination, and quality-affective reward optimization jointly improve the quality and emotional expressiveness of synthesized speech. In summary, our main contributions are as follows:

\begin{itemize}
\item We propose Janus-Talker, a neurobiologically inspired empathic CSS framework that understands dialogue context through dual-route affective-cognitive empathy and guides empathic speech generation.

\item We introduce a dual-route empathy mechanism, which combines rapid affective empathy perception, deliberative cognitive empathy reasoning, and affective-cognitive empathy coordination to obtain a \textit{Reconciled Empathic Expression}. We further develop EmoGRPO-based speech generation to optimize speech generation with quality and affective rewards.

\item Experiments on the NCSSD-EmCap dataset demonstrate that Janus-Talker outperforms advanced CSS baselines in both speech quality and affective expression.
\end{itemize}

\section{Related Work}
\subsection{Affective-Cognitive Empathy in Conversation}
Neurobiological studies generally conceptualize empathy as comprising two complementary routes: affective empathy and cognitive empathy \cite{hoffman1984interaction, singer2006neuronal}. Affective empathy involves the rapid perception and resonance of others' affective states, whereas cognitive empathy involves higher-level inference of others' mental states, perspectives, intentions, and underlying needs. Recent studies have incorporated affective-cognitive empathy into empathic dialogue modeling. APTNESS \cite{hu2024aptness} incorporates appraisal theory and affective support strategies to strengthen the affective and cognitive empathy capabilities of large language models. CASE \cite{zhou2023case} models users' situations, intentions, needs, and emotions through commonsense cognition and affective concept graphs, and aligns cognitive and affective information for empathic response generation. \citet{wu2025traits} further leverage personality traits and multimodal affective cues \cite{EIJL, WOS:001446505200005} to derive affective and cognitive control signals for personalized empathic dialogue generation. Different from these empathic dialogue methods, Janus-Talker has two key distinctions. 1) It introduces affective-cognitive empathy modeling into CSS to better understand the interlocutor's affective changes and underlying needs for target speech generation. 2) It coordinates affective and cognitive empathy through consistency assessment, complementary discussion, and conflict debate, producing a \textit{Reconciled Empathic Expression} to guide empathic speech generation.

\subsection{Explainable Reasoning for Interactive Agents}
Recent interactive agents increasingly adopt explainable reasoning mechanisms, such as chain-of-thought (CoT) \cite{wei2022chain, WOS:001269604100009}, theory-of-mind (ToM) \cite{rabinowitz2018machine}, and fast-and-slow thinking \cite{kahneman2011fast}, to better interpret user states and task contexts \cite{tian2025core, tian2026mm}. For example, C2SER \cite{zhao2025steering} integrates contextual perception and CoT reasoning to steer audio language models toward stable speech emotion recognition \cite{WOS:001356699700002}. DPT-Agent \cite{zhang2025leveraging} uses slow ToM-based reflection to guide fast decision-making in human-AI collaboration. Different from these explainable reasoning methods, Janus-Talker has two key distinctions. 1) It introduces dual-route affective-cognitive empathy understanding into CSS, where the affective route rapidly captures affective cues, while the cognitive route deliberatively reasons about affective causes, psychological needs, and the agent's response stance for target speech generation. 2) It further coordinates the two routes through empathy consistency assessment, complementary discussion, and conflict debate, producing a \textit{Reconciled Empathic Expression} to guide empathic speech generation.

\begin{figure*}
    \centering
    \includegraphics[width=1\linewidth]{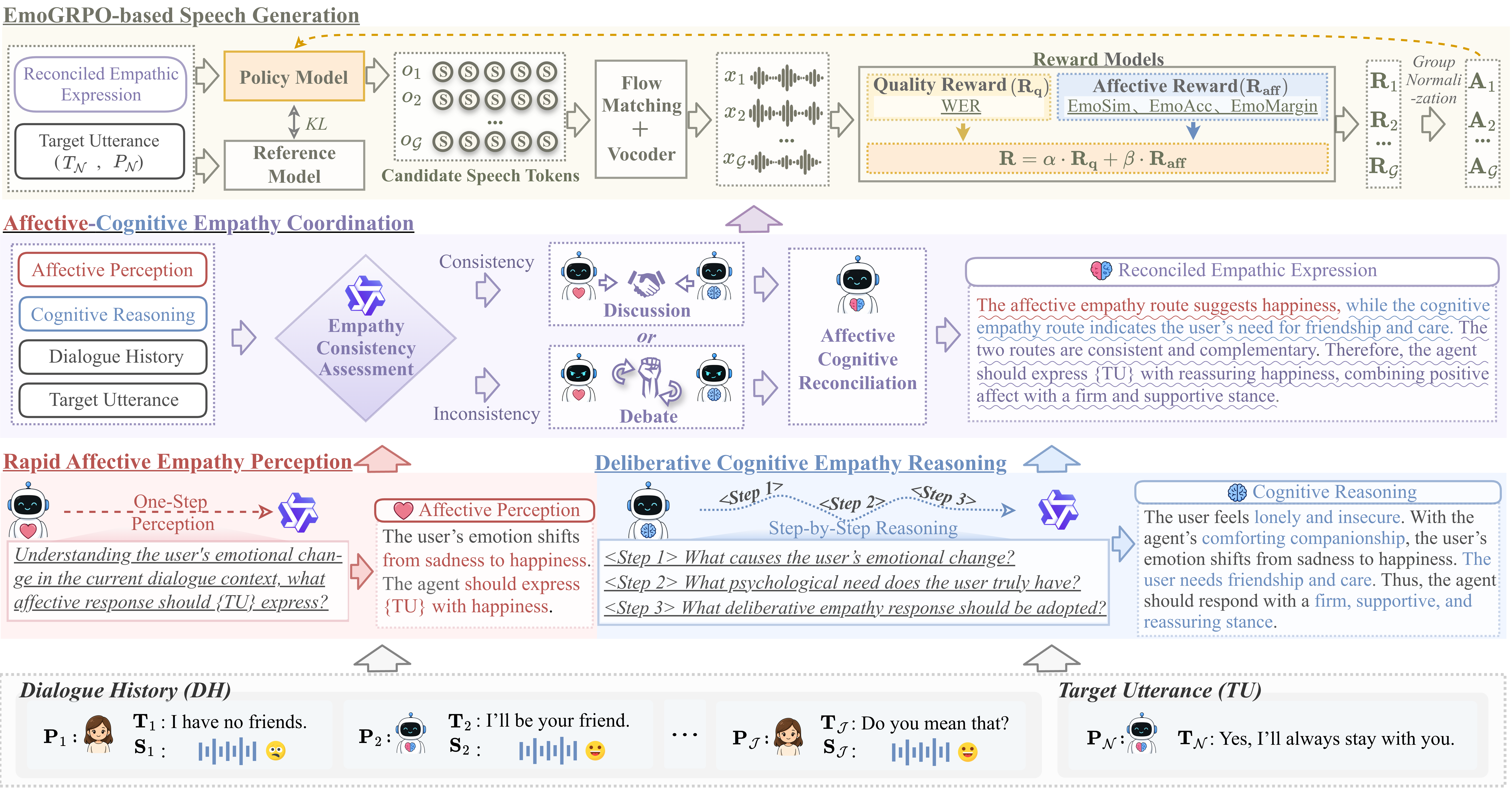}   
    \caption{Overall framework of Janus-Talker. Given dialogue history and the target utterance, Janus-Talker performs rapid affective empathy perception and deliberative cognitive empathy reasoning, coordinates the two empathy routes into a \textit{Reconciled Empathic Expression}, and uses EmoGRPO-based speech generation to synthesize empathic target speech.}
    \label{fig:main}
\end{figure*}

\subsection{Affective Reward-Guided Speech Generation}
Reinforcement learning optimizes a generation policy through reward signals, encouraging outputs with higher task-specific returns \cite{sutton1998reinforcement}. Group Relative Policy Optimization (GRPO) further compares multiple candidate outputs for the same input and estimates their relative advantages within the group, enabling stable optimization without an additional value model \cite{shao2024deepseekmath}. Recent studies have used affective rewards to improve speech generation. EMORL-TTS \cite{li2026emorl} adopts GRPO for fine-grained emotion control in TTS. \citet{arora2026optimizing} use an emotion-consistency reward to align generated speech with reference speech. RLAIF-SPA \cite{yang2025rlaif} optimizes prosodic-emotional alignment with LLM-generated labels and label-matching rewards. In Janus-Talker, the affective reward evaluates candidate speech from three complementary perspectives. \textit{EmoAcc} measures whether the generated speech matches the target emotion category,  \textit{EmoSim} evaluates its similarity to reference speech in a continuous affective space, and \textit{EmoMargin} encourages higher confidence in the target emotion over other emotions. Together, these rewards provide complementary preference signals for optimizing empathic speech expression.

\section{Task Definition}
A dialogue is formulated as a multi-turn interaction sequence between the user and the agent, denoted as $\{U_1, U_2, \ldots, U_{\mathcal{J}}, U_{\mathcal{N}}\}$. Here, $\{U_1, U_2, \ldots, U_{\mathcal{J}}\}$ represents the dialogue history, while $U_{\mathcal{N}}$ is the target utterance. Each historical utterance $U_i$ is represented as $\{\text{P}_i, \text{T}_i, \text{S}_i\}$, where $\text{P}_i$, $\text{T}_i$, and $\text{S}_i$ denote the speaker, text, and speech of the $i$-th turn, respectively. For the target utterance $U_{\mathcal{N}}$, the target speaker $\text{P}_{\mathcal{N}}$ and target text $\text{T}_{\mathcal{N}}$ are provided, and the objective is to synthesize the corresponding speech $\text{S}_{\mathcal{N}}$ conditioned on the dialogue history. In Janus-Talker, this task involves three key challenges: 1) understanding the user's affective changes, their causes, and underlying psychological needs from both affective and cognitive empathy perspectives; 2) coordinating affective empathy perception and cognitive empathy reasoning into a reconciled empathic expression; and 3) synthesizing target affective speech conditioned on the resulting empathic expression.

\section{Methodology: Janus-Talker}
In this paper, we propose \textbf{Janus-Talker}, a dual-route empathic CSS framework that understands dialogue context from affective and cognitive empathy. As shown in Figure~\ref{fig:main}, Janus-Talker contains four components. \textbf{1)} \textit{Rapid Affective Empathy Perception} quickly captures affective cues in the current dialogue, understands the user's affective change, and infers the affective response required by the target utterance. \textbf{2)} \textit{Deliberative Cognitive Empathy Reasoning} performs step-by-step reasoning over dialogue context to analyze the causes of affective change, the user's underlying psychological needs, and the agent's empathic response stance. \textbf{3)} \textit{Affective-Cognitive Empathy Coordination} integrates or calibrates affective perception and cognitive reasoning to obtain a \textit{Reconciled Empathic Expression}. \textbf{4)} \textit{EmoGRPO-based Speech Generation} uses the \textit{Reconciled Empathic Expression} to guide target speech generation and further optimizes candidate speech with quality and affective rewards.

\subsection{Rapid Affective Empathy Perception}

This module aims to capture affective cues from the dialogue history and produce an affective-side empathic judgment for the target utterance. 
Given the dialogue history \(DH\) and the target utterance \(TU\), we organize the speaker, text, speech, and emotion of each historical utterance, allowing the model to observe the user's affective trajectory throughout the dialogue. Specifically, we use Qwen3-Omni \cite{xu2025qwen3} as the affective empathy agent to perform one-step perception:
\begin{equation}
\mathcal{A}=f_{\mathrm{aff}}(DH,TU;P_{\mathrm{aff}})
\end{equation}
where \(f_{\mathrm{aff}}\) denotes the affective empathy agent, \(\mathcal{A}\) denotes \textit{Affective Perception}, and \(P_{\mathrm{aff}}\) is the affective perception prompt, with details provided in Appendix~A.5, \textit{Prompt 1}.
The serialized dialogue context and target utterance are fed into the agent, which identifies the user's affective change in the current dialogue and determines the affective perception that the target utterance should express. 

\subsection{Deliberative Cognitive Empathy Reasoning}

This module aims to provide a deeper explanation of the user's affective change from the perspective of cognitive empathy and infer the empathic response stance that the agent should adopt. 
Given \(DH\) and \(TU\), we use Qwen3-Omni as the cognitive empathy agent to perform step-by-step reasoning:
\begin{equation}
\mathcal{C}=f_{\mathrm{cog}}(DH,TU;P_{\mathrm{cog}})
\end{equation}
where \(f_{\mathrm{cog}}\) denotes the cognitive empathy agent, \(\mathcal{C}\) denotes \textit{Cognitive Reasoning}, and \(P_{\mathrm{cog}}\) is the cognitive reasoning prompt, with details provided in Appendix~A.5, \textit{Prompt 2}.
Specifically, the reasoning process includes three sequential steps: \textbf{1)} analyzing the cause of the user's affective change, \textbf{2)} inferring the user's underlying psychological needs, and \textbf{3)} determining the empathic response stance that the agent should adopt. Through this process, the module transitions from explaining "why the user expresses this emotion" to determining "how the agent should respond." Finally, \(\mathcal{C}\) describes the cause of the user's affective change, the underlying psychological needs, and the agent's response stance.

\subsection{Affective-Cognitive Empathy Coordination}

This module aims to reconcile rapid affective empathy perception and deliberative cognitive empathy reasoning, thereby providing an appropriate empathic condition for target speech generation. 
Given the \textit{Affective Perception} \(\mathcal{A}\) and \textit{Cognitive Reasoning} \(\mathcal{C}\), we first employ Qwen3-Omni to perform \textit{Empathy Consistency Assessment}:
\begin{equation}
(y,\delta)=f_{\mathrm{cons}}(DH, TU, \mathcal{A},\mathcal{C};P_{\mathrm{cons}}),
\quad y\in\{0,1\}
\end{equation}
where \(f_{\mathrm{cons}}\) denotes the empathy consistency assessment agent, \(y\) denotes the consistency label, \(\delta\) denotes the reason for consistency or inconsistency, and \(P_{\mathrm{cons}}\) is the consistency assessment prompt, with details provided in Appendix~A.5, \textit{Prompt 3}. According to the consistency result, the module performs either \textit{Discussion} or \textit{Debate}:
\begin{equation}
\mathcal{M}=
\begin{cases}
f_{\mathrm{disc}}(\mathcal{A},\mathcal{C},\delta;P_{\mathrm{disc}}), & y=1\\
f_{\mathrm{deb}}(\mathcal{A},\mathcal{C},\delta;P_{\mathrm{deb}}), & y=0
\end{cases}
\end{equation}
where \(f_{\mathrm{disc}}\) and \(f_{\mathrm{deb}}\) denote the discussion and debate agents, respectively, and \(\mathcal{M}\) denotes the intermediate coordination result, with details provided in Appendix~A.5, \textit{Prompts 4, 5}. 
For consistent cases, the \textit{Discussion} mode integrates complementary information from affective perception and cognitive reasoning into a more complete empathic expression. 
For inconsistent cases, the \textit{Debate} mode re-examines affective cues and contextual evidence, calibrating unsupported or conflicting interpretations. Finally, \textit{Affective-Cognitive Reconciliation} produces the final \textit{Reconciled Empathic Expression}:
\begin{equation}
\mathcal{R}=f_{\mathrm{rec}}(\mathcal{A},\mathcal{C},\mathcal{M};P_{\mathrm{rec}})
\end{equation}
where \(f_{\mathrm{rec}}\) denotes the affective-cognitive reconciliation agent, \(\mathcal{R}\) denotes the final \textit{Reconciled Empathic Expression}, and \(P_{\mathrm{rec}}\) is the reconciliation prompt, with details provided in Appendix~A.5, \textit{Prompt 6}.

\subsection{EmoGRPO-based Speech Generation}
This module aims to guide target speech generation with the \textit{Reconciled Empathic Expression} and further improve speech quality and emotional expression through reward optimization. It consists of two stages: \textit{Supervised Fine-Tuning} (SFT) \cite{radford2018improving} and \textit{Emotion-aware Group Relative Policy Optimization} (EmoGRPO) \cite{shao2024deepseekmath}.

In the SFT stage, we follow the training paradigm of CosyVoice2 \cite{du2024cosyvoice2}. Given the \textit{Reconciled Empathic Expression} \((\mathcal{R})\), target text \((T_{\mathcal{N}})\), and target speaker \((P_{\mathcal{N}})\), the text-speech language model is trained to predict the speech token sequence. The SFT objective is defined as:
\begin{equation}
\mathcal{L}_{\mathrm{SFT}}
= - \sum_{t=1}^{T} 
\log \pi_{\theta}(y_t \mid y_{<t}, \mathcal{R}, T_{\mathcal{N}}, P_{\mathcal{N}})
\end{equation}
where \(y_t\) denotes the \(t\)-th ground-truth speech token.

In the EmoGRPO stage, we initialize the policy model with the SFT model and freeze the SFT model as the reference model. For the same input condition \((\mathcal{R}, T_{\mathcal{N}}, P_{\mathcal{N}})\), the policy model samples \(\mathcal{G}\) candidate speech token sequences \(\{o_i\}_{i=1}^{\mathcal{G}}\), which are decoded into candidate speech waveforms \(\{x_i\}_{i=1}^{\mathcal{G}}\) through the Flow Matching decoder \cite{mehta2024matcha} and HiFi-GAN vocoder \cite{kong2020hifi}. For each candidate speech \((x_i)\), the total reward is computed by combining a quality reward and an affective reward:
\begin{equation}
R_i = \alpha R_q^i + \beta R_{\mathrm{aff}}^i
\end{equation}
where \(\alpha\) and \(\beta\) are the reward weights.

The quality reward \(R_q^i\) is computed from the Word Error Rate (WER) between the SenseVoice \cite{an2024funaudiollm} transcription of \(x_i\) and the target text \(T_{\mathcal{N}}\), encouraging speech intelligibility:
\begin{equation}
R_q^i =
1 - \tanh\left(
\gamma \cdot \mathrm{WER}\big(T_{\mathcal{N}}, \mathrm{SenseVoice}(x_i)\big)
\right)
\end{equation}
where \(\gamma\) is the scaling factor.

The affective reward \(R_{\mathrm{aff}}^i\) evaluates the emotional expression of candidate speech from three  aspects: \textit{EmoAcc}, \textit{EmoSim}, and \textit{EmoMargin}.

For \textit{EmoAcc}, we use the target-emotion probability of the generated speech extracted by emotion2vec \cite{ma2024emotion2vec} as the EmoAcc reward:
\begin{equation}
R_{\mathrm{acc}}^i
=
\left[
\mathrm{Proj}_{7}
\left(
\mathrm{emotion2vec}(x_i)
\right)
\right]_{c^{*}}
\end{equation}
where \(\mathrm{Proj}_{7}(\cdot)\) denotes the seven-class emotion probability distribution, and \(c^{*}\) is the target emotion category.

For \textit{EmoSim}, we compute the cosine similarity between the generated speech and the ground-truth speech in the continuous emotion representation space of emotion2vec:
\begin{equation}
R_{\mathrm{sim}}^i
=
\cos
\left(
\mathbf{z}_i,
\mathbf{z}^{*}
\right)
\end{equation}
where \(\mathbf{z}_i=\mathrm{emotion2vec}(x_i)\) and \(\mathbf{z}^{*}=\mathrm{emotion2vec}(x^{*})\) denote the emotion representations of the generated speech and the ground-truth speech, respectively.

For \textit{EmoMargin}, we measure whether the target emotion is more confident than the strongest non-target emotion in log-probability space:
\begin{equation}
R_{\mathrm{margin}}^i
=
\sigma
\left(
\log p_i(c^{*})
-
\max_{c \neq c^{*}} \log p_i(c)
\right)
\end{equation}
where \(\sigma(\cdot)\) is the sigmoid function.

For the \(\mathcal{G}\) candidate speech samples under the same input, we normalize their rewards within the group to obtain the relative advantage:
\begin{equation}
A_i =
\frac{
R_i - \mathrm{mean}(\{R_j\}_{j=1}^{\mathcal{G}})
}{
\mathrm{std}(\{R_j\}_{j=1}^{\mathcal{G}}) + \epsilon
}
\end{equation}

Then, EmoGRPO optimizes the policy according to the group-relative advantage, increasing the generation probability of high-reward candidates and decreasing that of low-reward candidates. Meanwhile, a Kullback-Leibler (KL) \cite{kullback1951information} divergence constraint with the reference model is introduced to prevent the policy from deviating excessively from the SFT model:

{\small
\begin{equation}
\mathcal{L}_{\mathrm{EmoGRPO}}
=
-\frac{1}{\mathcal{G}}
\sum_{i=1}^{\mathcal{G}}
\min\left(
\rho_i A_i,
\bar{\rho}_i A_i
\right)
+
\lambda_{\mathrm{kl}}
D_{\mathrm{KL}}(\pi_{\theta}\|\pi_{\mathrm{ref}})
\end{equation}
}
where \(\rho_i\) is the policy ratio, \(\bar{\rho}_i=\mathrm{clip}(\rho_i,1-\epsilon,1+\epsilon)\), \(\epsilon\) is the clipping threshold, and \(\lambda_{\mathrm{kl}}\) controls the strength of the KL divergence constraint.

\begin{table*}[t!]
\centering
\setlength{\tabcolsep}{4pt} 
\resizebox{\textwidth}{!}{
\begin{tabular}{lcccccccc}
\toprule
\textbf{Systems}  
& \textbf{N-DMOS} ($\uparrow$)  
& \textbf{E-DMOS} ($\uparrow$)   
& \textbf{WER} ($\downarrow$)   
& \textbf{MCD} ($\downarrow$)       
& \textbf{EAcc-e2v} ($\uparrow$)   
& \textbf{ESim} ($\uparrow$) 
& \textbf{EMargin} ($\uparrow$)
& \textbf{EAcc-SV} ($\uparrow$) \\ 

\midrule

BaseCSS  \textcolor{gray!77}{(\textit{ICASSP 2023})}    
& \dmos{3.257}{0.022}
& \dmos{3.058}{0.020}
& 25.69 
& 9.477 
& 43.28 
& 87.57 
& 50.83 
& 42.50 \\

ECSS  \textcolor{gray!77}{(\textit{AAAI 2024})}   
& \dmos{3.325}{0.015}
& \dmos{3.161}{0.040}
& 23.14 
& 8.435 
& 48.39 
& 91.09 
& 50.25 
& 47.11 \\

JELLY   \textcolor{gray!77}{(\textit{ICASSP 2025})}  
& \dmos{3.559}{0.017}
& \dmos{3.449}{0.036}
& 21.29 
& 8.369 
& 49.25 
& \cellcolor{ours_bg}\textbf{97.96} 
& 50.29 
& 54.56 \\

GPT-Talker \textcolor{gray!77}{(\textit{ACMMM 2024})}     
& \dmos{3.695}{0.032}
& \dmos{3.533}{0.016}
& 20.55 
& 8.063 
& 53.24 
& 93.41 
& 52.89 
& 52.17 \\

Chain-Talker \textcolor{gray!77}{(\textit{ACL 2025})}
& \dmos{3.821}{0.034}
& \dmos{3.594}{0.031}
& 15.07 
& 7.686 
& 57.16 
& 94.58 
& 49.12 
& 55.43 \\

AuEmoChat  \textcolor{gray!77}{(\textit{ACMMM 2026})}   
& \dmos{3.868}{0.029}
& \dmos{3.732}{0.018}
& 9.14 
& 6.847 
& 61.04 
& 96.47 
& 51.89 
& 48.86 \\

\midrule

\textbf{Janus-Talker}  
& \cellcolor{ours_bg}\bdmos{4.091}{0.018}
& \cellcolor{ours_bg}\bdmos{3.883}{0.020}
& \cellcolor{ours_bg}\textbf{6.71} 
& \cellcolor{ours_bg}\textbf{6.170} 
& \cellcolor{ours_bg}\textbf{61.53} 
& 97.45 
& \cellcolor{ours_bg}\textbf{60.43} 
& \cellcolor{ours_bg}\textbf{55.73} \\ 

\bottomrule
\end{tabular}
}
\caption{Subjective (95\% confidence interval \cite{yasuda23_interspeech}) and objective results with different baselines. 
\protect\colorbox{ours_bg}{Bright} indicates the best performance. Janus-Talker outperforms all baselines with p-value < 0.001.}
\label{main-exp}
\end{table*}

\begin{table*}[t]
  \centering
  \setlength{\tabcolsep}{4pt}
  \resizebox{\textwidth}{!}{
  \begin{tabular}{lcccccccc} 
    \toprule
    \textbf{Methods} 
    & \textbf{N-DMOS ($\uparrow$)} 
    & \textbf{E-DMOS ($\uparrow$)} 
    & \textbf{WER ($\downarrow$)} 
    & \textbf{MCD ($\downarrow$)}  
    & \textbf{EAcc-e2v ($\uparrow$)}  
    & \textbf{ESim ($\uparrow$)} 
    & \textbf{EMargin ($\uparrow$)}
    & \textbf{EAcc-SV ($\uparrow$)}\\
    \midrule

    \rowcolor{gary_1}
    \multicolumn{9}{l}{Ablations on Affective-Cognitive Empathy Understanding} \\
    \arrayrulecolor{gray!50} \hline 
    \arrayrulecolor{black}

    \hspace{2mm} \textit{Abl.1 w/o Cognitive Empathy}
    & \dmos{3.967}{0.038} & \dmos{3.598}{0.015} & 8.14 & 6.217 & 55.52 & 97.31 & 54.78 & 54.25 \\

    \hspace{2mm} \textit{Abl.2 w/o Affective Empathy}
    & \dmos{3.957}{0.030} & \dmos{3.649}{0.034} & 7.77 & 6.199 & 54.80 & 97.34 & 54.63 & 53.70 \\

    \hspace{2mm} \textit{Abl.3 w/o Empathy Coordination}
    & \dmos{3.826}{0.040} & \dmos{3.565}{0.017} & \underline{11.44} & 6.227 & 50.92 & 97.30 & \underline{51.87} & 52.90 \\

    \hspace{2mm} \textit{Abl.4 w/o Affective \& Cognitive}
    & \dmos{3.912}{0.013} & \underline{\dmos{3.544}{0.022}} & 7.54 & \underline{6.402} & 50.15 & 97.20 & 52.74 & 52.48 \\

    \midrule    

    \rowcolor{gary_1}
    \multicolumn{9}{l}{Ablations on EmoGRPO-based Speech Generation} \\
    \arrayrulecolor{gray!50} \hline 
    \arrayrulecolor{black}

    \hspace{2mm} \textit{Abl.5 w/o Quality Reward}
    & \dmos{3.819}{0.012} & \dmos{3.622}{0.042} & 8.09 & 6.297 & 57.68 & 97.32 & 57.30 & 54.45 \\

    \hspace{2mm} \textit{Abl.6 w/o Affective Reward}
    & \dmos{3.927}{0.027} & \dmos{3.613}{0.029} & 7.05 & 6.199 & 51.91 & 97.32 & 52.19 & \underline{50.00} \\

    \hspace{2mm} \textit{Abl.7 w/o EmoGRPO}
    & \dmos{3.908}{0.041} & \dmos{3.567}{0.015} & 7.19 & 6.286 & \underline{49.86} & \underline{96.50} & 53.61 & 50.95 \\

    \hspace{2mm} \textit{Abl.8 w/o SFT}
    & \underline{\dmos{3.777}{0.025}} & \dmos{3.677}{0.030} & 9.15 & 6.261 & 56.14 & 97.31 & 55.57 & \cellcolor{ours_bg}\textbf{56.80} \\

    \midrule

    \textbf{Janus-Talker}    
    & \cellcolor{ours_bg}\bdmos{4.091}{0.018} 
    & \cellcolor{ours_bg}\bdmos{3.883}{0.020} 
    & \cellcolor{ours_bg}\textbf{6.71} 
    & \cellcolor{ours_bg}\textbf{6.170} 
    & \cellcolor{ours_bg}\textbf{61.53} 
    & \cellcolor{ours_bg}\textbf{97.45} 
    & \cellcolor{ours_bg}\textbf{60.43} 
    & 55.73 \\

    \bottomrule
  \end{tabular}
  }
  \caption{Subjective and objective results with different ablation models. \underline{Underlined} values indicate the worst performance.}
  \label{tab:abl}
\end{table*}

\section{Experiments}
\subsection{Experimental Settings}
\textbf{Dataset.} We evaluate Janus-Talker on the open-source NCSSD-EmCap dataset \cite{hu-etal-2025-chain}, constructed from DailyTalk \cite{lee2023dailytalk}, NCSSD \cite{liu2024generative}, and MultiDialog \cite{park2024let}. It contains about 384 hours of speech, 18,580 dialogues, and 245,984 utterances, with an average of 13.2 turns per dialogue. The dataset covers 25 speakers, including 124,599 male-speaker and 121,385 female-speaker utterances. We split the dataset into training, validation, and test sets with a ratio of 8:1:1.

\textbf{Implementation Details.}
Janus-Talker is trained on 2 NVIDIA A100 GPUs and optimized with Adam using a learning rate of 1e-5. The model is trained in two stages. In the SFT stage, we use dynamic batching with 2 gradient accumulation steps. In the GRPO stage, both the prompt batch size and the group size are set to 4. More implementation details are provided in Appendix A.1.

\subsection{Baseline and Ablation Models}
\textbf{Baseline Models.}
To evaluate Janus-Talker, we compare it with representative empathic CSS baselines, including 
\textit{\textbf{BaseCSS}} \cite{guo2021conversational, lee2023dailytalk}, 
\textit{\textbf{ECSS}} \cite{liu2024emotion}, 
\textit{\textbf{JELLY}} \cite{cha2025jelly}, 
\textit{\textbf{GPT-Talker}} \cite{liu2024generative}, 
\textit{\textbf{Chain-Talker}} \cite{hu-etal-2025-chain}, and \textit{\textbf{AuEmoChat}} \cite{jia2026auemochat}.

\textbf{Ablation Models.}
To assess the contribution of each component in Janus-Talker, we conduct two groups of ablation studies. \textit{\textbf{1) Ablations on Affective-Cognitive Empathy Understanding:}} We evaluate the role of each empathy route and the coordination mechanism. \textit{Abl.1 w/o Cognitive Empathy} uses only Rapid Affective Empathy Perception. \textit{Abl.2 w/o Affective Empathy} uses only Deliberative Cognitive Empathy Reasoning. \textit{Abl.3 w/o Empathy Coordination} removes the consistency assessment and discussion/debate process, and directly summarizes the outputs of the two routes. 
\textit{Abl.4 w/o Affective \& Cognitive} removes the entire affective-cognitive empathy understanding module. 
\textit{\textbf{2) Ablations on EmoGRPO-based Speech Generation:}} We evaluate the effects of different rewards and training stages. 
\textit{Abl.5 w/o Quality Reward} removes the quality reward \(R_q\). \textit{Abl.6 w/o Affective Reward} removes the affective reward \(R_{\mathrm{aff}}\). \textit{Abl.7 w/o EmoGRPO} removes the EmoGRPO stage and uses only the SFT model. \textit{Abl.8 w/o SFT} removes the SFT stage and directly performs EmoGRPO training. More details of the baseline and ablation models are provided in Appendix A.2\&A.3.

\subsection{Evaluation Metrics}
\textbf{Subjective Metrics.}
We use Naturalness-DMOS (\textbf{N-DMOS}) \cite{streijl2016mean, liu2024emphasis, liu2025retrieval, jia2025intra, jia2025multimodal} to evaluate the perceptual naturalness and quality of synthesized speech, and Emotion-DMOS (\textbf{E-DMOS}) \cite{liu2024emotion, hu-etal-2025-chain} to evaluate whether the synthesized speech conveys emotionally appropriate expression according to the dialogue context. The subjective test involves 30 trained evaluators with English proficiency, who rate each sample after reading the dialogue context and listening to the synthesized speech.

\textbf{Objective Metrics.}
\textit{For speech quality}, we use Word Error Rate (\textbf{WER}) \cite{morris2004and} to evaluate speech intelligibility, and Mel Cepstral Distortion (\textbf{MCD}) \cite{kubichek1993mel} to evaluate acoustic distortion. 
\textit{For emotional expression}, we use three emotion2vec-based metrics: emotion accuracy (\textbf{EAcc-e2v}) to evaluate emotion classification accuracy, emotional similarity (\textbf{ESim}) to evaluate continuous emotional similarity, and emotion margin (\textbf{EMargin}) to evaluate the confidence gap between the target emotion and non-target emotions. 
We further use SenseVoice-based emotion accuracy (\textbf{EAcc-SV}) as an independent additional metric to evaluate emotion classification accuracy. More metrics details are provided in Appendix A.4.

\section{Results and Discussion}
In this section, we conduct extensive experiments to evaluate the effectiveness of Janus-Talker. We compare it with advanced CSS baselines, validate the proposed components through ablation studies, analyze different empathy understanding strategies and affective sub-rewards, and compare different LLMs as empathy agents. Additional analyses on the reference model in EmoGRPO, reward hyperparameters, discussion/debate cases, and cases using CoT/ToM-based empathy understanding are provided in Appendix B.

\subsection{Janus-Talker \textit{vs.} Baselines Results}
Table~\ref{main-exp} presents the subjective and objective results of Janus-Talker compared with advanced CSS baselines. Overall, Janus-Talker achieves the best performance on most metrics, demonstrating its effectiveness in both speech quality and emotional expression. \textbf{\textit{For subjective evaluations}}, Janus-Talker obtains the highest N-DMOS and E-DMOS scores, reaching 4.091 and 3.883, respectively, indicating that it generates more natural speech and conveys more appropriate emotional expression. \textbf{\textit{For objective evaluations}}, Janus-Talker shows clear advantages in speech quality and emotion-related metrics. Compared with the best-performing baselines on the corresponding metrics, Janus-Talker reduces WER from 9.14 to 6.71 and MCD from 6.847 to 6.170, indicating improved pronunciation accuracy and acoustic fidelity. For emotional expression, Janus-Talker improves EAcc-e2v from 61.04 to 61.53 and EMargin from 52.89 to 60.43, suggesting that the generated speech better matches the target emotion and provides clearer separation between the target emotion and non-target emotions. Janus-Talker also improves EAcc-SV from 55.43 to 55.73, further validating the robustness of its emotional expression under an independent emotion recognition model. Although JELLY achieves the highest ESim score, Janus-Talker delivers the best overall performance across subjective evaluations, speech quality metrics, and most emotion metrics. These results demonstrate that Janus-Talker effectively improves emotional expressiveness and speech quality by introducing affective-cognitive empathy understanding, empathy coordination, and EmoGRPO-guided preference optimization for speech generation.

\subsection{Ablation Results}
Table~\ref{tab:abl} presents the ablation results of Janus-Talker. Overall, removing any key component leads to performance degradation. \textbf{\textit{For affective-cognitive empathy understanding}}, \textbf{\textit{Abl.1 and Abl.2}} show that removing either cognitive empathy or affective empathy clearly reduces emotional expression. EAcc-e2v decreases from 61.53 to 55.52 and 54.80, respectively. This indicates that rapid affective perception and deliberative cognitive reasoning provide complementary guidance for empathic speech generation. \textbf{\textit{Abl.3}} removes the empathy coordination mechanism and directly summarizes the two route outputs, leading to a lower EMargin of 51.87. This shows that uncoordinated affective and cognitive understanding reduces the model's target-emotion confidence.  \textbf{\textit{Abl.4}} removes the whole affective-cognitive empathy understanding module, resulting in the worst E-DMOS of 3.544, which further verifies the effectiveness of the dual-route empathy design in improving emotional expressiveness. \textbf{\textit{For EmoGRPO-based speech generation}}, \textbf{\textit{Abl.5}} removes the quality reward, increasing WER from 6.71 to 8.09, showing that the quality reward is important for maintaining speech quality.  \textbf{\textit{Abl.6}} removes the affective reward, causing EAcc-e2v, EMargin, and EAcc-SV to drop to 51.91, 52.19, and 50.00, respectively, which confirms its role in improving emotion consistency and expression.  \textbf{\textit{Abl.7}} removes the entire EmoGRPO stage and obtains the worst EAcc-e2v and ESim scores, demonstrating the effectiveness of reward-driven optimization. \textbf{\textit{Abl.8}} removes SFT and directly applies EmoGRPO, resulting in the worst N-DMOS of 3.777 and a higher WER of 9.15. Although it obtains a slightly higher EAcc-SV, its weaker speech quality suggests that SFT provides necessary initialization for stable policy optimization. These results demonstrate that Janus-Talker benefits from the joint design of affective-cognitive empathy understanding and EmoGRPO-based speech generation.

\begin{table}[t]
  \centering
  \small
  \setlength{\tabcolsep}{3pt} 
  \resizebox{1\columnwidth}{!}{
  \begin{tabular}{lcccc} 
    \toprule
    \textbf{Methods} 
    & \textbf{EAcc-e2v ($\uparrow$)} 
    & \textbf{ESim ($\uparrow$)} 
    & \textbf{EMargin ($\uparrow$)} 
    & \textbf{EAcc-SV ($\uparrow$)}  \\
    \midrule
    
    \textbf{Janus-Talker} 
    & \cellcolor{ours_bg}\textbf{61.53}
    & \cellcolor{ours_bg}\textbf{97.45}
    & \cellcolor{ours_bg}\textbf{60.43}
    & \cellcolor{ours_bg}\textbf{55.73}\\

    \midrule
    
    \hspace{2mm} w/ ToM 
    & \cellcolor{sec_color}51.19
    & \cellcolor{sec_color}97.32
    & \cellcolor{sec_color}50.40
    & 52.48\\

    \hspace{2mm} w/ CoT
    & 49.34
    & 97.11
    & 49.13
    & \cellcolor{sec_color}54.55\\

    \bottomrule
  \end{tabular}
  }

  \caption{Results of different empathy understanding strategies.  \protect\colorbox{sec_color}{Dark} indicates the second-best performance.}
  \label{tab:empathy_strategy_analysis}
\end{table}

\subsection{Analysis of Empathy Understanding Strategies}
To analyze the effect of different empathy understanding strategies, we compare Janus-Talker with two variants using ToM and CoT reasoning. Both variants perform single-route empathic reasoning, with implementation details provided in Appendix~A.2. As shown in Table~\ref{tab:empathy_strategy_analysis}, Janus-Talker achieves the best performance across all emotion-related metrics, improving EAcc-e2v, ESim, EMargin, and EAcc-SV to 61.53, 97.45, 60.43, and 55.73, respectively. Compared with the ToM and CoT variants, Janus-Talker obtains a much higher EMargin, indicating that affective--cognitive empathy coordination provides more discriminative emotional guidance for target speech generation. These results demonstrate that the proposed dual-route empathy understanding is more effective than directly using ToM or CoT reasoning for empathic CSS.

\begin{figure}
    \centering
    \includegraphics[width=0.9\linewidth]{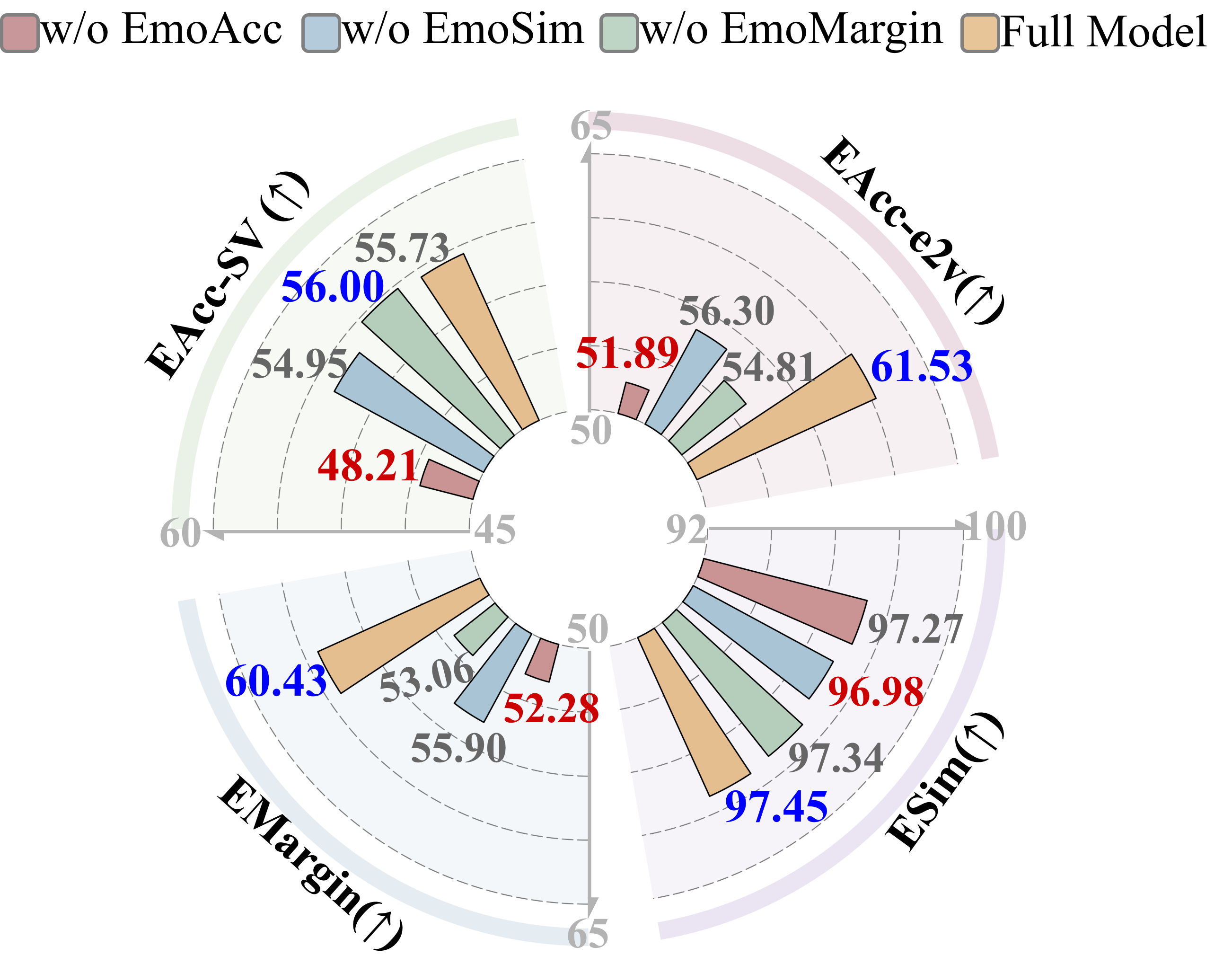} 
    \caption{Analysis results of affective sub-rewards. \textcolor{best_blue}{Blue} values indicate the best performance, while \textcolor{worst_red}{red} values indicate the worst performance.}
    \label{fig:subaff}
\end{figure}

\subsection{Analysis of Affective Sub-Rewards}
To verify the individual contribution of each affective sub-reward, we remove the EmoAcc, EmoSim, and EmoMargin rewards separately, as shown in Figure \ref{fig:subaff}. \textit{\textbf{For w/o EmoAcc}}, EAcc-e2v and EAcc-SV decrease from 61.53 to 51.89 and from 55.73 to 48.21, respectively, proving its importance for target emotion prediction.  \textit{\textbf{For w/o EmoSim}}, ESim drops from 97.45 to 96.98, showing its role in preserving emotion similarity. \textit{\textbf{For w/o EmoMargin}}, EMargin decreases from 60.43 to 53.06, confirming its effectiveness in enhancing emotion discriminability. These results demonstrate that the three affective sub-rewards jointly improve emotional expression.

\subsection{Analysis of Different LLMs as Empathy Agents}
To analyze the influence of different LLMs as empathy agents, we compare \textit{Qwen3-Omni} \cite{xu2025qwen3}, \textit{Step-Audio-R1} \cite{tian2025step}, \textit{Qwen2.5-Omni} \cite{xu2025qwen25omni}, \textit{Kimi-Audio} \cite{ding2025kimi}, and \textit{Step-Audio-mini} \cite{wu2025step} on EAcc-e2v, ESim, EMargin, EAcc-SV, and the average inference time (InferTime), as shown in Table~\ref{tab:backbone_analysis}. Overall, Qwen3-Omni achieves the best performance on most emotion metrics, including EAcc-e2v, ESim, and EMargin, indicating stronger emotion understanding and more discriminative empathic guidance. Step-Audio-R1 obtains the best EAcc-SV score. Kimi-Audio achieves the best inference efficiency but shows weaker emotional expression performance. Qwen3-Omni provides the best overall balance between empathic emotional expression and inference cost, and is adopted as the empathy agent in Janus-Talker.

\begin{table}[t]
  \centering
  \normalsize
  \setlength{\tabcolsep}{1.5pt} 
  \resizebox{\columnwidth}{!}{
  \begin{tabular}{@{}lccccc@{}} 
    \toprule
    \textbf{LLMs} 
    & \textbf{EAcc-e2v ($\uparrow$)} 
    & \textbf{ESim ($\uparrow$)} 
    & \textbf{EMargin ($\uparrow$)} 
    & \textbf{EAcc-SV ($\uparrow$)} 
    & \textbf{InferTime ($\downarrow$)} \\
    \midrule
    
    \textbf{Qwen3-Omni} 
    & \cellcolor{ours_bg}\textbf{61.53} 
    & \cellcolor{ours_bg}\textbf{97.45} 
    & \cellcolor{ours_bg}\textbf{60.43} 
    & \cellcolor{sec_color}55.73
    & 12.20 \\

    Step-Audio-R1
    & \cellcolor{sec_color}53.25 
    & 97.31 
    & 52.63 
    & \cellcolor{ours_bg}\textbf{57.71}
    & 13.54 \\

    Qwen2.5-Omni
    & 52.00 
    & 96.95 
    & 51.70 
    & 55.25
    & \cellcolor{sec_color}10.19 \\

    Kimi-Audio 
    & 51.19 
    & \cellcolor{sec_color}97.38 
    & 51.71 
    & 55.18
    & \cellcolor{ours_bg}\textbf{7.02} \\

    Step-Audio-mini
    & 50.66 
    & 97.31 
    & \cellcolor{sec_color}54.96 
    & 52.88
    & 12.02 \\

    \bottomrule
  \end{tabular}
  }

  \caption{Results with different LLM-based empathy agents.}
  \label{tab:backbone_analysis}
\end{table}

\section{Conclusion and Future Work}
In this work, we propose Janus-Talker, an empathic CSS framework. It combines rapid affective perception and deliberative cognitive reasoning to capture both immediate affective cues and deeper psychological needs, and further coordinates the two routes through consistency assessment, complementary discussion, and conflict debate. The resulting \textit{Reconciled Empathic Expression} provides empathic guidance for speech generation, while EmoGRPO optimizes the generation process with quality- and affect-aware rewards. Experimental results show that Janus-Talker improves emotional expressiveness and speech quality over existing CSS baselines. In future work, we will extend Janus-Talker to more diverse dialogue scenarios and improve the efficiency of agent empathy reasoning. More detailed limitations and future work are provided in Appendix C.

\section{Acknowledgments}
The work of Rui Liu was supported by the General Program (No. 62476146) of the National Natural Science Foundation of China, the Young Elite Scientists Sponsorship Program by CAST (No. 2024QNRC001), the Outstanding Youth Project of the Inner Mongolia Natural Science Foundation (No. 2025JQ011), the Key R\&D and Achievement Transformation Program of Inner Mongolia Autonomous Region (No. 2025YFHH0014), and the Central Government Fund for Promoting Local Scientific and Technological Development (No. 2025ZY0143). The work of Zhenqi Jia was supported by the 2026 Graduate Research and Innovation Project of Inner Mongolia Autonomous Region (No. 2026YJGKC027). The work of Haizhou Li was supported by the Program for Guangdong Introducing Innovative and Entrepreneurial Teams (No. 2023ZT10X044).

\bibliography{aaai2027}

\end{document}